\documentclass[fleqn,10pt,twocolumn]{wlscirep}
\usepackage[utf8]{inputenc}
\usepackage[T1]{fontenc}
\usepackage{bm}
\usepackage{algorithm}
\usepackage{algorithmic}
\usepackage{amsmath}
\usepackage{amsthm}
\usepackage{multirow}

\theoremstyle{plain}

\theoremstyle{definition}

\usepackage{dblfloatfix}
\definecolor{upColor}{RGB}{17,138,21}
\definecolor{downColor}{RGB}{174,36,67}
\usepackage{tabularx}
\usepackage{nicematrix}
\usepackage{subcaption}
\usepackage{xcolor}

\usepackage[most]{tcolorbox}

\newtcolorbox{takeawaybox}[1]{
    width=\linewidth,
    colback=black!2,
    colframe=black!70,
    coltitle=white,
    fonttitle=\bfseries\sffamily\small,
    title=#1,
    boxrule=0.8pt,
    arc=2mm,
    left=3pt, right=3pt, top=3pt, bottom=3pt,
    fontupper=\small
}

\title{ A Mathematical Theory of AI Flow for Communication}
\author[]{Jiangjing Hu} 
\author[]{Cheng Yuan} 
\author[]{Jiawei Shao} 
\author[]{Xuelong Li} 

\affil[]{Institute of Artificial Intelligence, China Telecom (TeleAI), Shanghai, China} 

\affil[]{Corresponding author: Xuelong Li (xuelong\_li@ieee.org)

}

\begin{abstract}
In the 1940s, Shannon and Weaver classified communication problems into three levels, i.e., the Symbol Level (Level A), the Semantic Level (Level B), and the Effectiveness Level (Level C). However, these levels still lack a unified theoretical framework. Here, artificial intelligence~(AI) Flow develops a unified graph entropy formulation to characterize the information needed to achieve the communication objective of each level, which reveals a new principle of information compression that bridges all three levels. On this basis, we further introduce computational complexity into the theoretical framework, which is not considered in classical information theory. Moreover, since the tradeoff between information compression capacity and computational cost remains theoretically unexplored, we formulate three laws of AI Flow based on graph entropy. Specifically, the Law of Information Capacity quantifies the information compression capacity of a system relative to its computational cost, measuring how efficiently a system trades computation for bandwidth. Then, when computing power is insufficient, collaboration between small and large models within the same family can improve computational efficiency through relay inference. The Law of Familial Model quantifies this computational efficiency gain at fixed information compression capacity.  Furthermore, multi-model ensembling is employed to overcome the limited capability of a single model, and the Law of Multi-model Collaboration describes how attainable information compression capacity scales with the parameter budget. Through the theoretical framework, AI Flow opens a new avenue for the development of future communication.

\end{abstract}

\begin{document}

\flushbottom
\maketitle

\thispagestyle{empty}

\section*{Introduction}
\begin{figure}[!t]
  \centering
  \includegraphics[width=\linewidth,height=0.56\textheight,keepaspectratio]{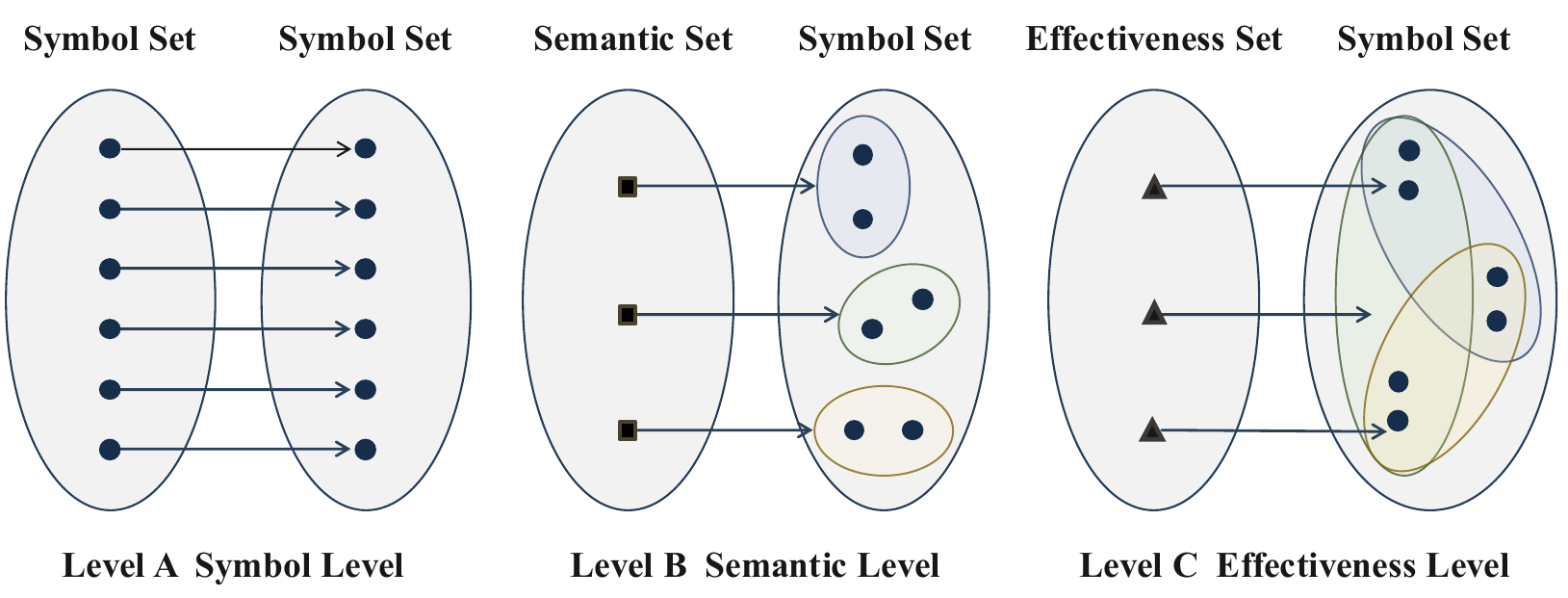}
\caption{\textbf{Mapping structures across the three levels of communication.}
Level A (Symbol Level) preserves a one-to-one mapping between source symbols and transmitted symbols for accurate source reconstruction. Level B (Semantic Level) uses a many-to-one mapping from source data to transmitted semantic symbols to preserve the intended meaning. Level C (Effectiveness Level) allows many-to-many mappings with overlapping symbol groups, guiding encoding and transmission according to the utility of information for achieving system goals. Circles denote syntactic symbols, squares denote semantic representations, and triangles denote effectiveness-oriented representations.}
  \label{fig:level abc}
\end{figure}

\begin{figure}[!t]
  \centering
  \includegraphics[width=\linewidth,height=0.5\textheight,keepaspectratio]{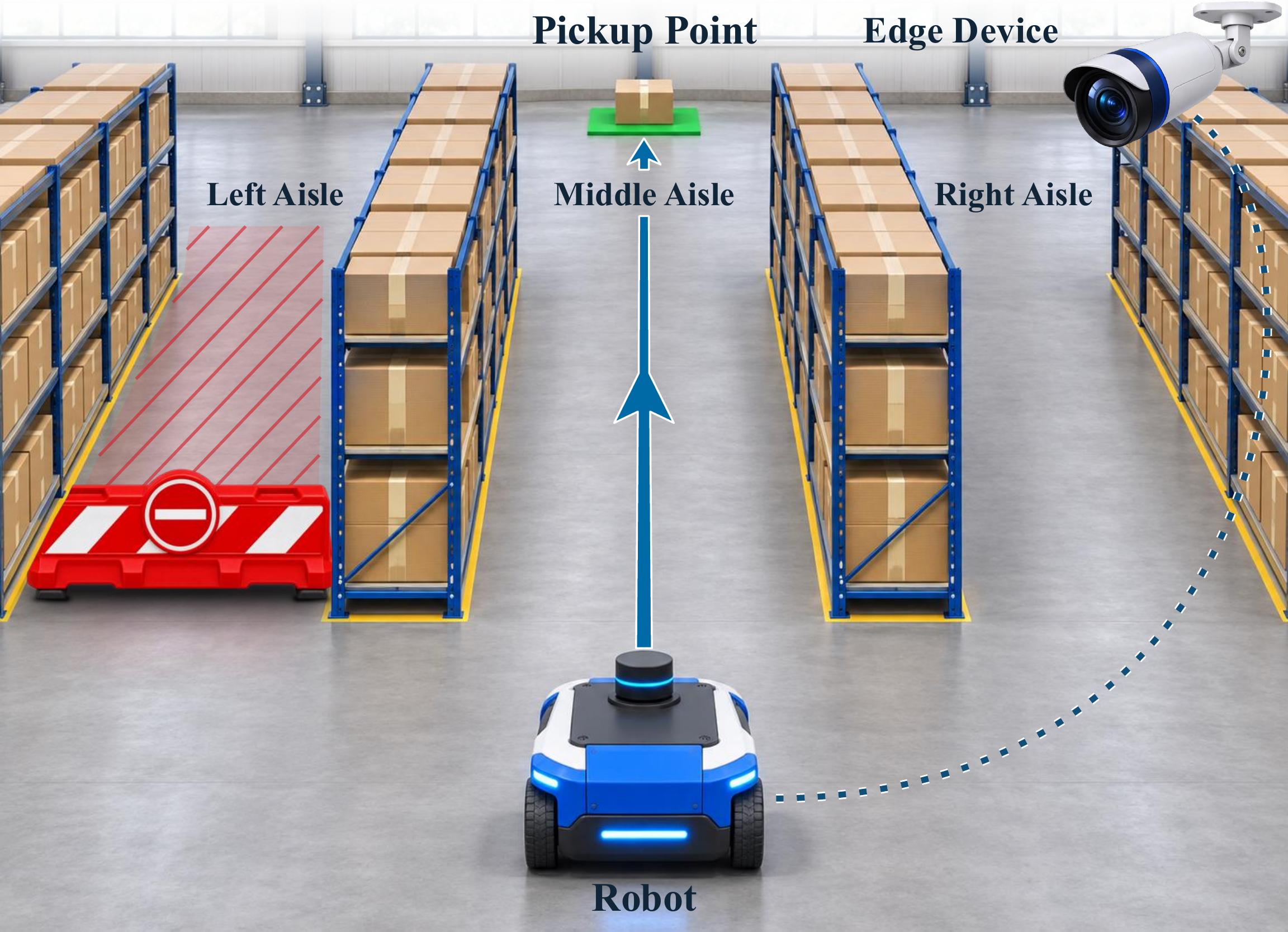}
\caption{\textbf{A warehouse routing scenario for the three levels of communication.}
An edge device equipped with a camera captures the warehouse scene and transmits information to help a robot select one of three aisles leading to a pickup point.
In the illustrated scenario, a barrier blocks the left aisle, leaving the middle and right aisles as two feasible routes.
The dashed line represents the communication link between the edge device and the robot, while the solid blue arrow indicates the selected route through the middle aisle.}
  \label{fig:level abc scenario}
\end{figure}

\begin{figure}[!t]
  \centering

  \begin{subfigure}[t]{\linewidth}
    \centering
    \includegraphics[width=\linewidth]{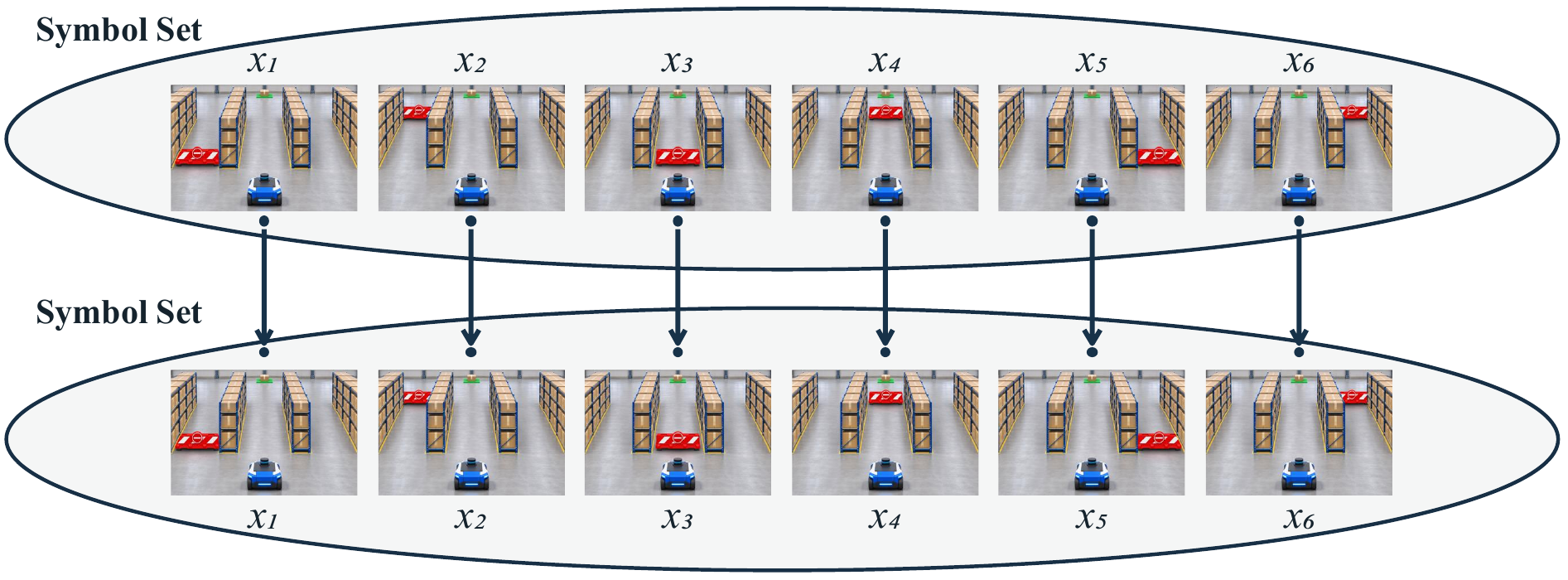}
    \caption{Level~A (Symbol Level)}
    \label{fig:level_a}
  \end{subfigure}
  
  \vspace{0.5em}

  \begin{subfigure}[t]{\linewidth}
    \centering
    \includegraphics[width=\linewidth]{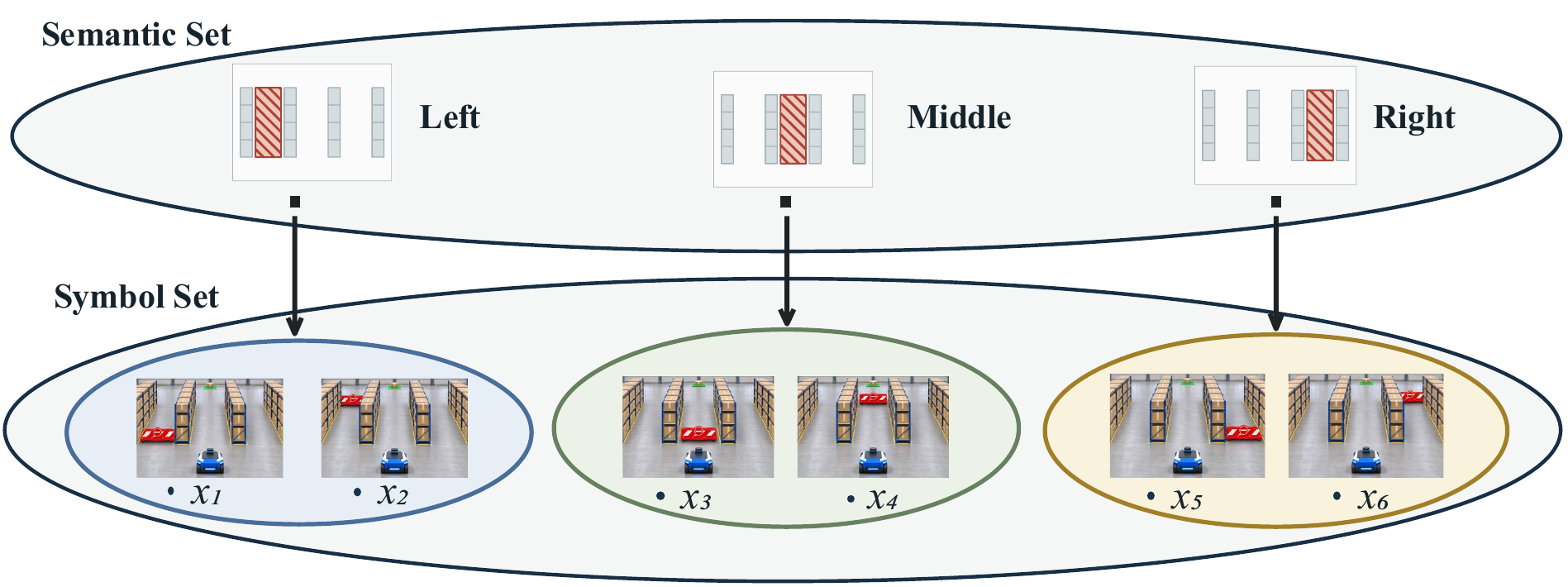}
    \caption{Level~B (Semantic Level)}
    \label{fig:level_b}
  \end{subfigure}
  
  \vspace{0.5em}

  \begin{subfigure}[t]{\linewidth}
    \centering
    \includegraphics[width=\linewidth]{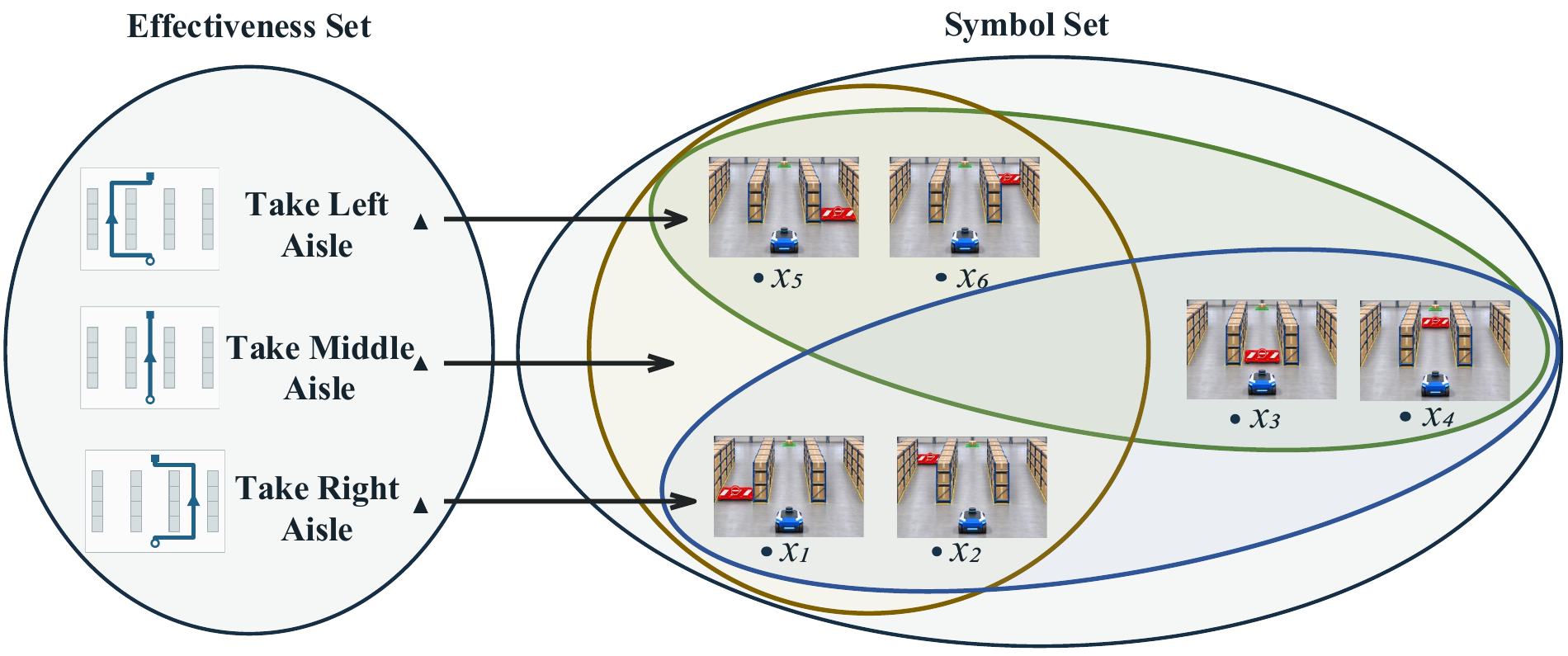}
    \caption{Level~C (Effectiveness Level)}
    \label{fig:level_c}
  \end{subfigure}

  \caption{\textbf{An example of the three levels of communication in warehouse routing.}
  An edge device transmits information to help a robot choose one of three aisles leading to a pickup point. Each of the six possible source images \(x_1,\ldots,x_6\) shows a barrier at one of two positions in the left, middle or right aisle.
  Level~A (Symbol Level) reconstructs each source image exactly.
  At Level~B (Semantic Level), the two images showing the same blocked aisle map to the same semantic features, and only the semantic features are transmitted.
  At Level~C (Effectiveness Level), each source image maps to two feasible routes to the pickup point, and each route is valid for four source images. Only the representation of the selected route is transmitted.
  }
  \label{fig:level abc example}
\end{figure}

In the 1940s, Shannon and Weaver classified communication problems into three levels in classical information theory~\cite{weaver1953recent}, as illustrated in Fig.~\ref{fig:level abc}. Level A (Symbol Level) preserves a one-to-one mapping between source data and transmitted symbols, enabling accurate source reconstruction at the receiver. Level B (Semantic Level) uses a many-to-one mapping from source data to transmitted semantic symbols, allowing different source data with the same meaning to share a representation and ensuring accurate transmission of the semantic representation. Level C (Effectiveness Level) extends this to a many-to-many mapping between syntactic symbols and transmitted representations, where symbol groups can overlap. At this level, information is encoded and transmitted according to its utility for achieving the system’s goals. 
For example, consider an edge device transmits information to a warehouse robot to select one of three aisles leading to a pickup point, as shown in Fig.~\ref{fig:level abc scenario}. Specifically, the six source images \(x_1,\ldots,x_6\) show a barrier at one of two positions in the left, middle or right aisle. As illustrated in Fig.~\ref{fig:level abc example},
at Level~A (Symbol Level), each source image is reconstructed exactly. This one-to-one mapping preserves the precise position of the barrier.
At Level~B (Semantic Level), the two images showing the same blocked aisle map to the same semantic features, and only the semantic features are transmitted.
At Level~C (Effectiveness Level), each source image maps to two feasible routes to the pickup point, and each route is valid for four source images. Only the representation of the final selected route is transmitted. 

\begin{figure*}[!t]
  \centering
  \includegraphics[width=\linewidth,height=0.5\textheight,keepaspectratio]{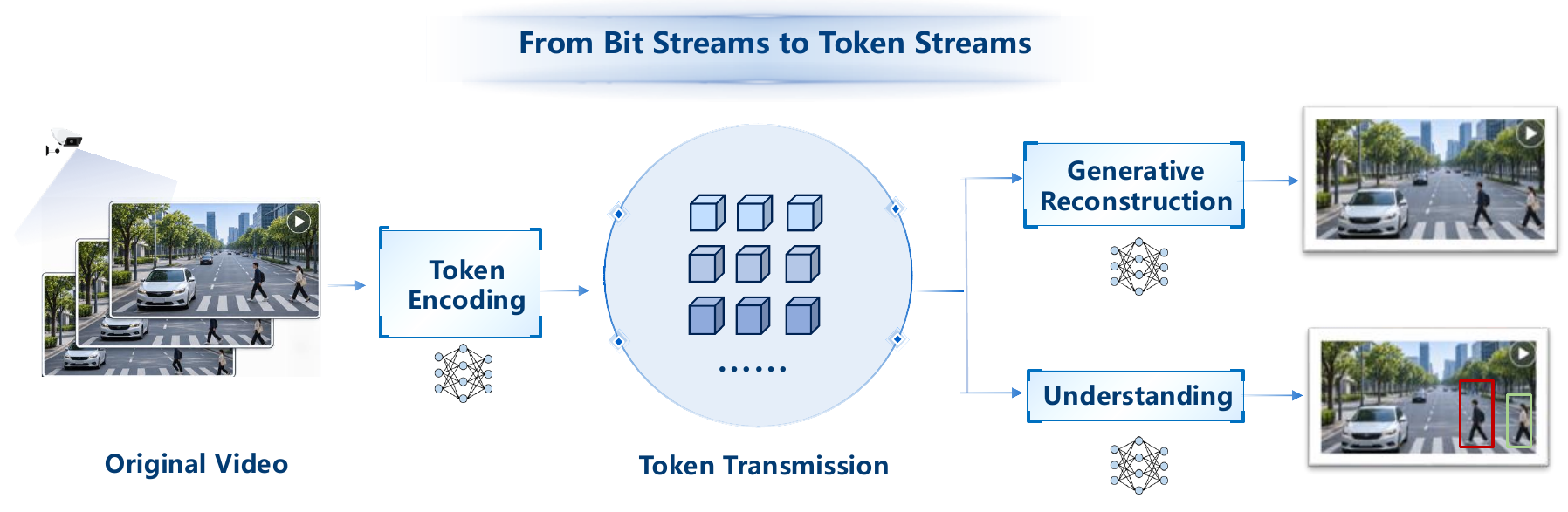}
\caption{\textbf{An overview of AI Flow.}
AI Flow shifts communication from bit streams to unified token streams. Source data is encoded into tokens that support both generative reconstruction and effectiveness understanding at the receiver. This common representation enables AI Flow to bridge the Symbol Level (Level A), Semantic Level (Level B) and Effectiveness Level (Level C) of communication.}
  \label{fig:aiflow}
\end{figure*}

In the era of large foundation models~(LFMs), artificial intelligence~(AI) Flow~\cite{shao2025ai,an2026ai,duan2026efficient,wang2025skill,chen2026generative2} bridges the above levels by transmitting a unified encoded token stream that supports  generative reconstruction and effectiveness understanding simultaneously, as shown in Fig.~\ref{fig:aiflow}. Specifically, the receiver can use a generative model to reconstruct the source data from the key information within the  received tokens without requiring exact recovery of every pixel, and it can also use those tokens directly to understand the scene and perform a task.  By bridging these levels, AI Flow integrates semantic, generative, task-oriented and related communication paradigms into a unified framework for intelligence flow. 
However, there still lacks a unified mathematical theory framework that characterizes the information compression principle of the three communication levels.


In the existing studies, to establish a mathematical theory of communication, Shannon introduced information entropy and channel capacity. On this basis, the coding theorems  that characterize the fundamental limits of reliable information transmission are derived ~\cite{shannon1948mathematical}. Shannon framed the engineering problem of communication as reproducing a message exactly  at the receiver, irrespective of its meaning.  These theories remain fundamental, but their canonical objective is to reconstruct syntactic symbols accurately. However, in Level B and Level C, AI Flow poses a different problem, where the transmitter not need to transmit all the original syntactic symbols,  and source inputs that are visually, syntactically or statistically different can be equivalent for a given task, whereas two apparently similar inputs can require different decisions. Therefore, a theory for AI Flow should specify which differences between possible inputs matter for a given task, and which of those differences the receiver can resolve through model inference.

Recent developments in task-oriented communication have begun to address this mismatch by replacing exact reconstruction with meaning preservation~\cite{yuan2025task,pei2025task,xie2026towards,gao2025survey}. Here, a representative information-theoretic formulation is the information bottleneck principle, which compresses the source data into a compact representation while preserving the information that is useful for the downstream task~\cite{tishby2000information,shao2021learning}. In edge inference, task-oriented communication systems have adopted this idea to transmit compact features that are informative for classification, detection or other downstream tasks, rather than transmitting raw data for reconstruction. Moreover, Niu and Zhang proposed a mathematical theory of semantic communication that  defines semantic entropy and establishes coding limits for compression and reliable transmission of semantic information~\cite{niu2024mathematical}.
However, these information-theoretic measures do not explicitly specify which inputs must remain distinguishable for a given task. They also do not directly capture how information compression capability of a model affects the required communication rate. Consequently, a more structural information measure is needed to describe the communication rate under task-induced equivalence and distinguishability constraints.

Furthermore, graph entropy provides a natural mathematical language for this purpose. In graph entropy-based source coding, a graph is defined over the source dataset, where edges represent pairs of source symbols that must not be confused under the receiver's operational requirement~\cite{korner1971coding}. A valid representation can merge non-adjacent vertices, but it must keep adjacent vertices distinguishable. Thus, the graph reformulates communication from transmitting complete source identities to preserving only the distinguishability relations required by the task.
K{\"o}rner introduced graph entropy for coding an information source with an ambiguous alphabet~\cite{korner1971coding}. Witsenhausen later showed that zero-error source coding with decoder side information can be formulated through graph coloring~\cite{witsenhausen1976zero}. Alon and Orlitsky related achievable source coding rates to graph entropies~\cite{alon1996source}, while Orlitsky and Roche characterized the rate required for functional compression using the conditional entropy of a naturally defined characteristic graph~\cite{orlitsky1995coding}. Overall, these studies support an interpretation of graph entropy as measuring not raw source information, but the information needed to preserve task-relevant distinctions under a given operational constraint.

Motivated by this connection, we develop a graph entropy-based theoretical formulation for AI Flow to provide a unified measure of the information required for communication at Level A, Level B and Level C. Graph entropy characterizes the communication rates based on which inputs the receiver must distinguish. 
For each downstream task, we construct a task distinguishability graph whose vertices correspond to source states and whose edges indicate pairs of states that must remain distinguishable for correct  task completion. As the operational objective moves from symbol recovery to semantic interpretation and then to effectiveness-driven decision making, the required graph becomes progressively coarser and the corresponding communication rate decreases accordingly. In this framework, intelligent inference acts as a mechanism for reducing residual graph entropy, where a model can infer source distinctions from context, side information or learned priors, thereby decreasing the number of distinctions that must be explicitly preserved. Meanwhile, the computational cost of achieving this reduction is also an important factor. However, computational complexity is not  considered in classical information theory.
We therefore formulate three laws of AI Flow to evaluate system efficiency theoretically by jointly considering information compression capacity and the corresponding computational cost based on graph entropy. Specifically, the Law of Information Capacity quantifies the information compression capacity of a system relative to its computational cost, measuring how efficiently a system trades computation for bandwidth~\cite{yuan2025information,fan2026computation}. Information capacity thus provides a theoretical measure of a model’s information compression efficiency and guides the optimization of model architectures. Then, when the computing power is insufficient, the collaboration of small and large models in the same model family can improve computational efficiency through relay inference~\cite{song2025theoretical}. The Law of Familial Model quantifies this computational efficiency gain at fixed information compression capacity. This provides theoretical guidance for designing low-cost, computationally efficient and evolvable familial models. Furthermore, multi-model ensembling is employed to overcome the limited capability of a single model, and the Law of Multi-model Collaboration describes how attainable information compression capacity scales with the parameter budget~\cite{lu2025law}. This characterizes how intelligence emerges through multi-model collaboration, providing a theoretical foundation for distributed intelligence.

We empirically validate this theoretical framework through a text compression task~\cite{chen2025tool}. Text compression is a particularly suitable instantiation because the connection between prediction, entropy and code length has been central to information theory since Shannon's study of the entropy of printed English, and modern autoregressive language models naturally provide token-level predictive distributions. Given such a distribution, the negative log-likelihood of the observed text provides an estimate of the residual uncertainty after model inference. Under entropy coding, this estimate corresponds closely to the ideal code length associated with the predictive model. We therefore use autoregressive negative log-likelihood as an operational estimator of residual graph entropy and inference floating-point operations~(FLOPs) as a measure of computational cost~\cite{sardana2023beyond}. Experiments on 39 open-source large language models~(LLMs) from 13 model series and four heterogeneous text datasets show approximate intra-family stability of information capacity across model scales. Meanwhile, within a model family, the computational efficiency gain of relay inference over non-relay inference increases with the degree of homology between the small and large models. Moreover, the information compression capacity of a model ensemble increases with the model size according to a power law. Through the theoretical framework, AI Flow opens a new avenue for the development of future communication.


\section*{Results}

In this section, we introduce the results of the three theoretical laws under graph entropy formulation, i.e. the Law of Information Capacity, the Law of Familial Model and the Law of Multi-model Collaboration. We verify the theory on  text compression by measuring information capacity across model families and datasets, quantifying the inference efficiency gain of relay inference over non-relay inference within model families, and examining how information compression capacity scales with parameter budget in ensemble and non-ensemble systems.

\begin{figure*}[!t]
  \centering
  \includegraphics[width=\linewidth,height=0.56\textheight,keepaspectratio]{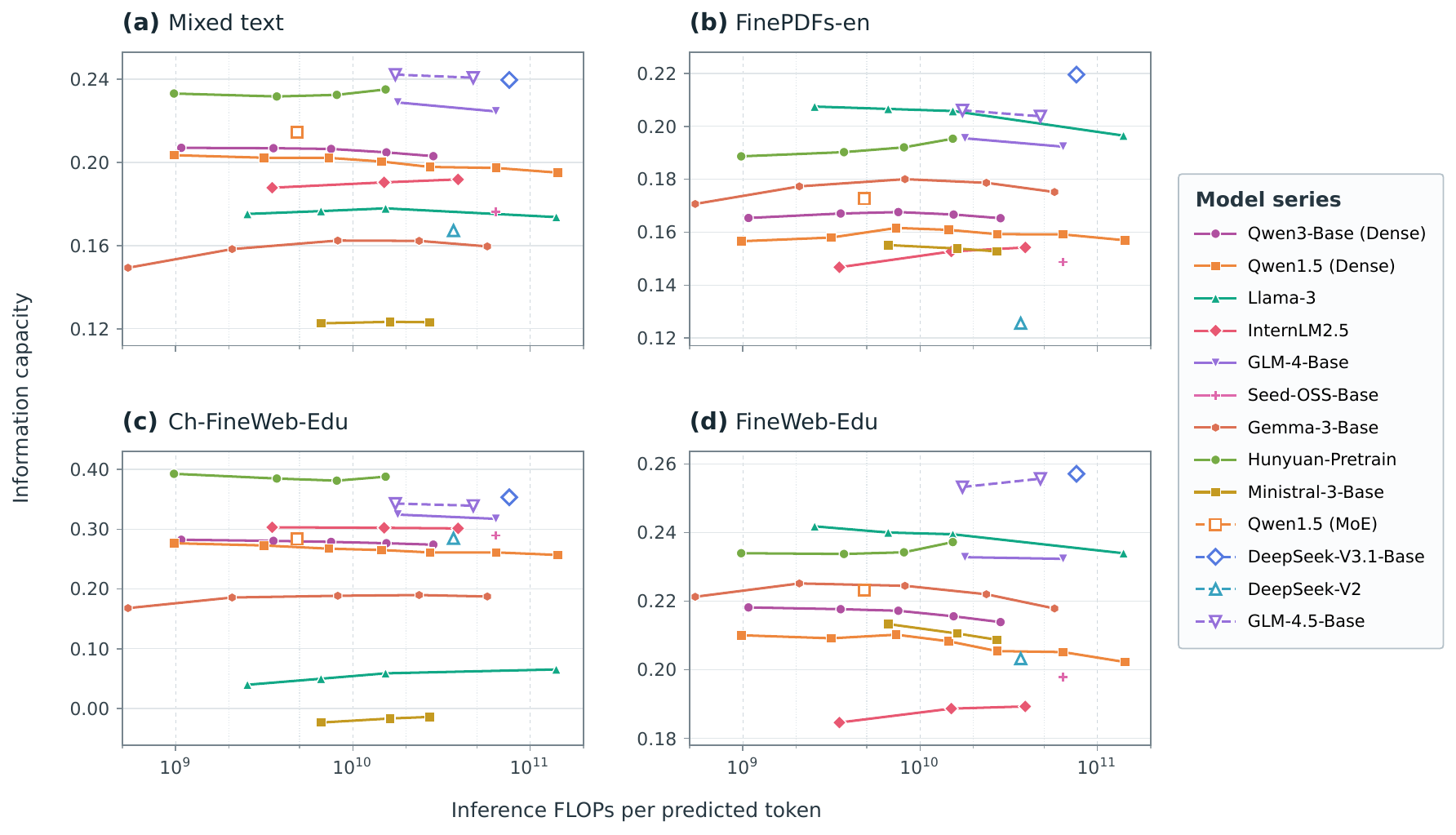}
  \caption{\textbf{Information capacity of different model series across datasets.} Lines connect the information capacities of models of different sizes within the same series, with inference cost measured in FLOPs per predicted token. Models within the same series exhibit near-constant information capacity across scales. Variation in values of information capacity across datasets suggests that language distribution, corpus format and domain influence how efficiently models reduce uncertainty in text.}
  \label{fig:ic}
\end{figure*}

\subsection*{Results of Information Capacity}
Based on graph entropy, the  information capacity can be formulated as
\begin{equation}
\mathrm{IC}_q({M})
=
\frac{
B(S)
-
H_{G_q^{{M}}}(S\mid Q=q)
}
{\log_2 N_M}.
\end{equation}
Here \(\mathrm{IC}_q({M})\) denotes the information capacity of model \({M}\) for task \(q\). The cost \(N_M\) is a numerical computation cost measured in a fixed reference unit. 
The graph \(G_q^{{M}}\) denotes the task distinguishability graph induced by the capability of model \({M}\), and \(N_M\) denotes the computational cost of model \({M}\). The numerator represents the amount of information reduced with model \({M}\) under task \(q\), as the system moves from the original data size \(B(S)\) to the graph entropy \(H_{G_q^{{M}}}(S\mid Q=q)\) enabled by the model capability. Meanwhile, the denominator represents the computational cost required to achieve such information reduction.

We evaluate the information capacity across four heterogeneous text datasets on  text compression task: Mixed text, FinePDFs-en~\cite{kydlicek2025finepdfs}, Ch-FineWeb-Edu~\cite{yu2025opencsg} and FineWeb-Edu~\cite{penedo2024fineweb}. These datasets cover mixed multilingual text, English PDF-derived text, Chinese educational web text and English educational web text. We further evaluate 39 open-source LLMs from 13 model series, including Qwen3-Base~\cite{qwen2025qwen3}, Qwen1.5~\cite{qwen2023technical}, Llama-3~\cite{dubey2024llama3}, InternLM2.5~\cite{cai2024internlm2}, GLM-4-Base~\cite{zeng2024chatglm}, Seed-OSS-Base, Gemma-3-Base~\cite{gemmateam2025gemma3}, Hunyuan-Pretrain~\cite{hunyuan2024large}, Ministral-3-Base~\cite{liu2026ministral3}, DeepSeek-V3.1-Base~\cite{deepseekai2024deepseekv3}, DeepSeek-V2~\cite{deepseekai2024deepseekv2}, GLM-4.5-Base~\cite{glmteam2025glm45} and mixture of experts~(MoE) variants of Qwen1.5. The model collection includes both dense and MoE architectures and contains multiple scales within several series.

Fig.~\ref{fig:ic} shows the information capacity of different model series across the four datasets. A consistent pattern is that models from the same model series tend to have similar information capacity values even when their inference FLOPs differ substantially. The increase in model scale can reduce residual coding cost, but it also increases computational expenditure. The information capacity therefore remains approximately stable when these two quantities follow a similar scaling relationship.
This intra-series stability suggests that information capacity is strongly influenced by model properties such as architecture, tokenizer, training data and optimization recipe. Parameter scale alone does not fully determine the per-computation compression benefit. This observation also suggests that evaluating several representative scales of a model series can be sufficient to estimate the information capacity of other scales within the same series, without exhaustively benchmarking every model.

Meanwhile, the information capacity differs across model series, with rankings that depend on the evaluation corpus. GLM-4.5-Base leads on Mixed text, whereas DeepSeek-V3.1-Base achieves the highest values on both English datasets. Hunyuan-Pretrain ranks first on Ch-FineWeb-Edu, while Llama-3 performs strongly on English text but ranks near the bottom on the Chinese corpus. Although leading MoE models often outperform dense alternatives, the strong performance of Hunyuan-Pretrain and the lower capacity of DeepSeek-V2 suggest that sparse architecture alone does not guarantee higher efficiency. These comparisons highlight the joint roles of architecture, tokenization and training-data alignment in determining how effectively a model trades computation for bandwidth.

\begin{figure}[!t]
  \centering
  \includegraphics[width=\linewidth,height=0.56\textheight,keepaspectratio]{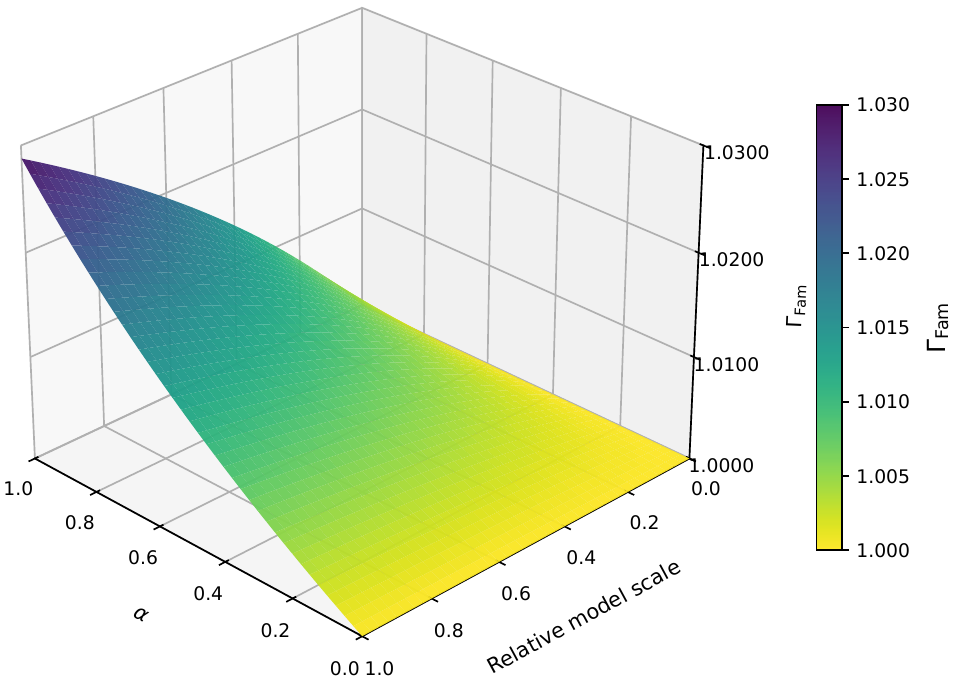}
  \caption{\textbf{Inference efficiency gain \(\Gamma_{\mathrm{Fam}}\) of familial Qwen3-Base (Dense) on Mixed
text dataset.}
  The gain coefficient \(\Gamma_{\mathrm{Fam}}\) above $1$ indicate that relay inference achieves higher information capacity than non-relay inference within the same model family. 
Moreover, \(\Gamma_{\mathrm{Fam}}\) increases with the degree of homology \(\alpha\), supporting the advantage of inter-feature reuse and indicating increasingly pronounced inference efficiency gains under highly homologous familial models.}
  \label{fig:familial}
\end{figure}

\subsection*{Results of Familial Model}

A model family consists of models that share  representation spaces and architectural designs, but differ in scale~\cite{liu2023online,zhu2026speech}. Such models can perform relay-style inference in which smaller models process easier tasks, while larger models continue inference with the previous representation output from smaller models only when needed~\cite{leviathan2023fast}. This differs from non-relay inference, where each model is invoked independently from the raw input. The Law of Familial Model quantifies the efficiency advantage of relay-style inference over non-relay inference within a model family at comparable information compression capacity, thereby providing a theoretical basis for training and selecting familial models that enable effective reuse of intermediate representations.

Specifically, let \(\Gamma_{\mathrm{Fam}}\) denote the information capacity gain of relay inference over non-relay inference for a  model family. Assuming the same positive information reduction under both inference schemes, this gain is expressed as
\begin{equation}
\Gamma_{\mathrm{Fam}}
=
\frac{
\mathrm{IC}_{q}^{\mathrm{relay}}
}{
\mathrm{IC}_{q}^{\text{non-relay}}
}
=
\frac{
\log_2\!\left(N_{\mathrm{small}}+N_{\mathrm{large}}\right)
}{
\log_2\!\left[N_{\mathrm{large}}+(1-\alpha)N_{\mathrm{small}}\right]
}.
\label{eq:fam_gain_layer_results}
\end{equation}
Here \(\mathrm{IC}_{q}^{\mathrm{relay}}\) and \(\mathrm{IC}_{q}^{\text{non-relay}}\) denote the information capacities under relay and non-relay inference for the same task \(q\), respectively. The quantities \(N_{\mathrm{small}}\) and \(N_{\mathrm{large}}\) are the inference computational costs of the smaller and larger models within the model family, measured as numerical FLOP counts per input under the same evaluation setting.
Moreover, the degree of homology \(\alpha\in[0,1]\) is defined as the proportion of input samples for which the larger model can inherit and reuse the smaller model's intermediate computation. For the remaining proportion \(1-\alpha\), this computation cannot be reused, and the larger model must restart inference from the raw input. Thus, a higher \(\alpha\) indicates stronger  homology degree between the models and greater compatibility for computational reuse. Under the specific model family, successful reuse avoids repeating the smaller model's computation, giving a total cost of \(N_{\mathrm{large}}\), whereas non-relay inference incurs \(N_{\mathrm{small}}+N_{\mathrm{large}}\). The average relay cost is therefore \(N_{\mathrm{large}}+(1-\alpha)N_{\mathrm{small}}\), with additional transfer and adaptation overhead neglected.

We evaluate the inference efficiency gain of relay inference compared to non-relay inference within the familial Qwen3-Base (Dense) models using  text compression on the Mixed text dataset. Fig.~\ref{fig:familial} illustrates how the inference efficiency gain \(\Gamma_{\mathrm{Fam}}\) varies with relative model scale and the degree of homology \(\alpha\). Relative model scale is defined as the ratio of the smaller model's size to the larger model's size, with inference cost assumed to scale proportionally. 
As shown in Fig.~\ref{fig:familial}, \(\Gamma_{\mathrm{Fam}}>1\) when both relative model scale and the degree of homology \(\alpha\) are positive, with equality when either quantity is zero.  Relay inference reduces the total computation required to achieve the same information reduction by reusing intermediate computation. It therefore achieves higher information capacity than non-relay inference, yielding greater communication savings per unit of logarithmic computational cost.
Furthermore, \(\Gamma_{\mathrm{Fam}}\) increases with \(\alpha\), indicating that stronger degree of homology produces a greater inference efficiency advantage. A higher degree of homology enables computational reuse for a larger proportion of inputs, reducing the work repeated during independent model invocation. This advantage becomes more pronounced at larger relative model scales, where the smaller model performs more computation that can potentially be reused.
These results provide guidance for selecting and optimizing familial models. Selecting familial models with compatible intermediate representations and improving the degree of homology during training can reduce redundant computation and support more efficient relay inference.






\begin{figure}[!t]
  \centering
  \includegraphics[width=\linewidth,height=0.56\textheight,keepaspectratio]{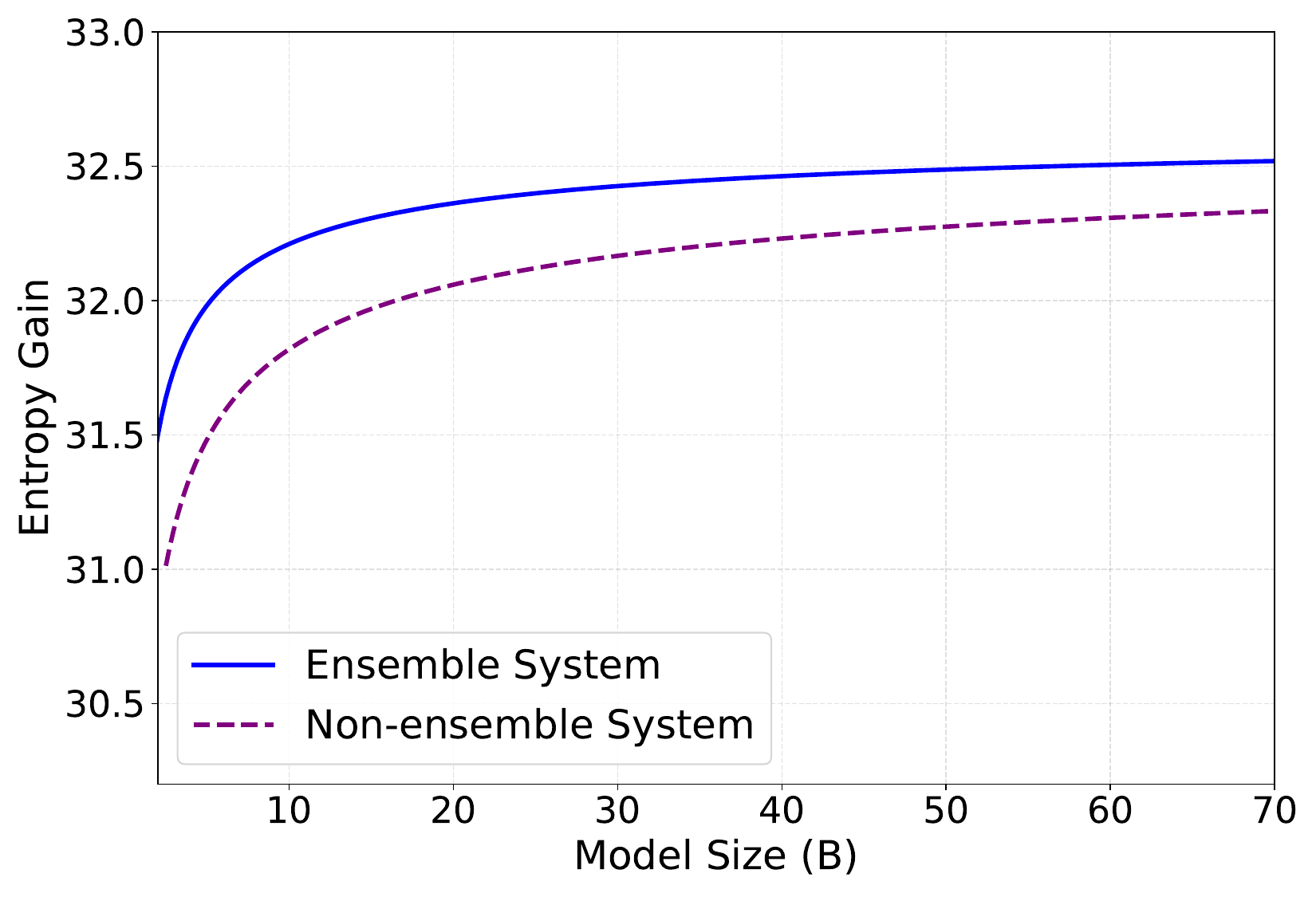}
\caption{\textbf{The entropy gain comparison between ensemble and non-ensemble systems on Mixed text dataset.}
At comparable computational cost, the ensemble system achieves greater entropy gains than the non-ensemble baseline. As the model parameter count increases, its entropy gain converges to a higher upper-bound.}
  \label{fig:integrate}
\end{figure}


\subsection*{Results of Multi-model Collaboration}

A multi-model ensemble coordinates the predictions of several models by selecting or combining them for each input, whereas a non-ensemble system applies the models independently. For either system, entropy gain is the reduction in the number of bits that must be transmitted after model-based compression relative to the original source description. We evaluate the Law of Multi-model Collaboration on Mixed text dataset. The entropy gain of ensemble or non-ensemble system increases with the parameter budget \(P\), following the fitted saturating power law 
\begin{equation}
\Delta H(P)=\Delta H_{\infty}-AP^{-\beta}.
\label{eq:entropy_gain_scaling}
\end{equation}
Here, \(P>0\) denotes the model parameter budget, and \(\Delta H(P)\) is the corresponding entropy gain. The fitted parameter \(\Delta H_{\infty}\) represents the asymptotic upper bound as \(P\to\infty\), while \(A>0\) controls the magnitude of the gap to this bound and \(\beta>0\) governs its rate of decay.
The positive scaling exponents indicate increasing entropy gain with diminishing marginal returns as model scale grows. Fig.~\ref{fig:integrate} presents this scaling behavior. The fitted relations for the ensemble and non-ensemble systems are
\begin{equation}
\begin{aligned}
\Delta H_{\mathrm{ens}}(P)
&=32.68-1.75P^{-0.57},\\
\Delta H_{\text{non-ens}}(P)
&=32.64-2.57P^{-0.50},
\end{aligned}
\label{eq:ensemble_fitted_scaling}
\end{equation}
where \(P\) is measured in billions of parameters. The similar exponents indicate comparable scaling behavior. The ensemble system achieves greater fitted entropy gains at matched parameter budgets and approaches a higher asymptotic upper bound.
This advantage is consistent with the complementary predictive capabilities of different models. Differences in architecture, training data and learned representations can enable models to capture distinct linguistic regularities and resolve different sources of uncertainty. Coordinating these capabilities can therefore reduce residual graph entropy more effectively than independent model invocation, allowing more information to be omitted from transmission while preserving task effectiveness.
Within the graph entropy framework, the higher fitted asymptotic entropy gain corresponds to a lower residual communication requirement in the large model limit. These findings support the Law of Multi-model Collaboration and suggest that complementary model capabilities can improve collective performance beyond independent model operation, indicating the potential for emergent system-level intelligence.

\section*{Discussion}

This work provides a graph entropy formulation of AI Flow that measures the amount of information needed to achieve the communication objectives of Shannon and Weaver's three communication levels. By representing information entropy through the source state distinctions required for the task completion, the framework unifies the information measurement across all three levels of communication, from the Symbol Level through the Semantic Level to the Effectiveness Level. On this basis, the three laws characterize the trade-off between information compression capacity and computational cost for individual models, relay inference within model families, and model ensembles.

The Law of Information Capacity measures the efficiency of trading computation for communication savings by normalizing entropy gain by computational cost. The approximate intra-family stability observed in text compression indicates that improved information compression capacity at larger model scales is balanced by increased inference cost. Evaluating representative scales can therefore help estimate the information capacity of other models within the same family. 

The Law of Familial Model identifies representation reuse by relay inference in familial models can achieve higher information capacity. When relay and non-relay inference preserve the same entropy gain, inheriting intermediate representation reduces the computation cost of achieving that gain. The analysis of model families illustrates how this advantage increases with the degree of homology  \(\alpha\), defined as the proportion of inputs permitting computational reuse. These findings motivate training and selecting familial models with compatible intermediate representations. The law can also guide the joint training of models within a family for relay inference across devices, edge servers, and the cloud.

The Law of Multi-model Collaboration characterizes the entropy gain attainable through model ensemble.  Ensemble and non-ensemble systems follow saturating power-law relationships between entropy gain and the parameter budget. Ensemble systems achieve higher gains and higher fitted upper-bound, with broadly comparable scaling exponents \(\beta\). These patterns are consistent with complementary predictive capabilities reducing residual graph entropy beyond the non-ensemble baseline. The higher fitted limits suggest greater potential for collective capability arising from model coordination.


Several limitations warrant further investigation. The current evidence concerns text compression, and extensions to perception, control and multimodal reasoning require task-specific definitions of distinguishability and effectiveness. Empirical capacity values also depend on tokenizer normalization and the dataset-specific offset, which require sensitivity analysis. The familial model neglects transfer and adaptation overhead, while the ensemble asymptotes are extrapolated from finite model scales. Broader evaluations should therefore assess scaling uncertainty and measure realized entropy gain alongside computation, memory, latency, energy and communication overhead. Such validation would clarify when computational reuse and model complementarity yield practical improvements in information capacity.

\section*{Methods}

In this section, we present the theoretical and empirical methodology underlying the three laws. We first introduce the information-theoretic interpretation of graph entropy and connect it to information capacity estimation through  text compression. We then derive the efficiency gain achieved by familial relay inference and describe the  scaling analysis used to quantify multi-model collaboration gains.

\subsection*{Graph entropy representation of AI Flow}

To characterize AI Flow from a unified information-theoretic perspective, the problem can be abstracted as a graph entropy problem. For a given task \(q\), let the set of source states be denoted by \(\mathcal{S}\), and define the task distinguishability graph as
\begin{equation}
G_q=(\mathcal{S},\mathcal{E}_q),
\end{equation}
where \(G_q\) denotes the task distinguishability graph associated with task \(q\), \(\mathcal{S}\) is the vertex set consisting of all possible source states, and \(\mathcal{E}_q\) is the edge set specifying which pairs of states must remain distinguishable. Each vertex in \(G_q\) represents a possible source state, and each edge represents a task-relevant distinction required for completing task \(q\). If two source states \(s_i\) and \(s_j\) must be distinguished for task \(q\), then
\begin{equation}
(s_i,s_j)\in \mathcal{E}_q.
\end{equation}
Here \(s_i,s_j\in \mathcal{S}\) are source states, and \(i\) and \(j\) index the states.
If the two states are equivalent with respect to the task outcome, or if their ambiguity can be resolved by the  intelligent model using contextual information, prior knowledge, or reasoning capability, then
\begin{equation}
(s_i,s_j)\notin \mathcal{E}_q.
\end{equation}
Therefore, the edge set \(\mathcal{E}_q\) represents the state distinctions that must be explicitly preserved by the communication system. Unlike conventional Shannon entropy, which is concerned with the complete information content of the source, graph entropy focuses on which states must remain distinguishable under a specific task constraint and which states can be merged. In other words, graph entropy no longer requires the communication system to fully reconstruct the original data, while only requiring the system to preserve the distinguishable information necessary for task completion.
On this basis, the graph entropy can be represented as
\begin{equation}
H_{G_q}(S\mid Q=q).
\end{equation}
Here \(S\) is the source random variable taking values in \(\mathcal{S}\), \(Q\) is the task random variable, and \(q\) is its specified realization. All entropies and code lengths use base-two logarithms and are measured in bits.
It represents the amount of  information that must be transmitted to complete task \(q\). Accordingly, the communication rates at the Symbol Level (Level A), Semantic Level (Level B), and Effectiveness Level (Level C) can be uniformly expressed as
\begin{align}
R_A(q)&=H_{G_q^A}(S\mid Q=q),\\
R_B(q)&=H_{G_q^B}(Z_q\mid Q=q),\\
R_C(q)&=H_{G_q^C}(S\mid Q=q).
\end{align}
For task \(q\) and \(i\in\{A,B,C\}\), \(R_i(q)\) denotes the communication rate at Level~\(i\) in bits per source symbol, and \(H_{G_q^i}(\cdot)\) denotes the corresponding graph entropy. The variable \(Z_q\) is a  semantic representation of \(S\) that preserves the distinctions required for task \(q\).
These three rates satisfy the following inequality:
\begin{equation}
R_C(q)\leq R_B(q)\leq R_A(q).
\end{equation}
This inequality indicates that Symbol Level communication transmits the largest amount of information, thus it can contain substantial task-irrelevant details. Semantic Level communication removes part of this redundancy, yet can still retain excessive semantic information. Effectiveness Level communication further restricts information transmission to the minimal state distinctions required by the task distinguishability graph. AI Flow unifies communication across these three levels within a common theoretical framework grounded in graph entropy.

\subsubsection*{Information-theoretic interpretation of graph entropy}

For the task graph \(G_q\), let \(\mathcal{I}(G_q)\) denote the collection of independent sets, each containing no pair of adjacent states. We assume that every such set admits a common receiver output acceptable for all its member states. A valid description can therefore be represented by a random independent set \(V\) containing the realized source state. These sets may overlap, allowing a state to admit multiple valid descriptions. Graph entropy is defined by
\begin{equation}
H_{G_q}(S\mid Q=q)
=
\min_{\substack{
P_{V\mid S,Q=q}:\\
\Pr[V\in\mathcal{I}(G_q),\,S\in V\mid Q=q]=1
}}
I(S;V\mid Q=q).
\label{eq:graph_entropy_variational}
\end{equation}
Here \(S\) is the source random variable, \(Q\) is the task variable, and \(I(S;V\mid Q=q)\) denotes conditional mutual information. The minimization is over conditional distributions of the description \(V\), with logarithms taken to base two.

For a fixed task \(q\) and a source that is conditionally independent and identically distributed, graph entropy characterizes the minimum asymptotic expected description length per source symbol under zero-error preservation of the graph's distinguishability constraints. Operationally, a valid block encoder assigns different descriptions to any two source sequences containing adjacent states at any coordinate. Coding over sufficiently long blocks approaches the graph-entropy rate while allowing the receiver to recover a task-valid description.

At a fixed source distribution, removing edges enlarges the collection of admissible independent sets and therefore cannot increase the minimum mutual information. When receiver knowledge and model inference allow additional states to share a valid description, the effective graph can become sparser and its entropy can decrease. This monotonicity provides the information-theoretic basis for quantifying how model capability reduces the information that must be explicitly communicated.

\subsection*{Law of Information Capacity}

The core principle of the Law of Information Capacity is to quantify the efficiency with which computation is traded for communication bandwidth. Model inference can reduce the information that must be explicitly transmitted by resolving task-relevant distinctions using available context and prior knowledge. Within the graph-entropy formulation, this capability reshapes the task distinguishability graph, where a weaker model requires more distinctions to be preserved through communication whereas a stronger model can resolve some of these distinctions through inference, allowing the corresponding edges to be removed and reducing the residual graph entropy.
Information capacity measures this communication saving relative to the computational cost required to achieve it. Specifically, it quantifies the reduction in information to be transmitted per unit of logarithmic computational cost, thereby characterizing the efficiency of computation-assisted, task-oriented compression. A stronger model may achieve greater information reduction, but it also requires more computation. Therefore, its information capacity increases only when the additional reduction outweighs the increase in logarithmic computational cost. In AI Flow, the objective is therefore to use computation efficiently to reduce communication bandwidth requirements while preserving task effectiveness. This principle provides guidance for optimizing generative transmission~\cite{chen2026generative}. A generative model can reconstruct task-relevant content at the receiver, reducing the information that must be transmitted. The Law of Information Capacity helps balance these communication savings against computational cost, guiding the choice of models and transmitted tokens.

\subsubsection*{Information capacity estimation via text compression}

Text compression provides an operational setting for estimating information capacity~\cite{deletang2024language}. Given a tokenized sequence \(x_{1:L}=(x_1,x_2,\ldots,x_L)\), a decoder-only LLM \({M}\) predicts the next-token distribution \(p(x_i\mid x_{<i};{M})\). Under ideal entropy coding, the code length of token \(x_i\) is approximated by
\begin{equation}
-\log_2 p(x_i\mid x_{<i};{M}).
\label{eq:nll_token}
\end{equation}
Here \(L>1\) is the number of tokens, \(i\) is the token index, \(x_i\) is the observed token, \(x_{<i}=(x_1,\ldots,x_{i-1})\) is its preceding context, and \(p(\cdot\mid x_{<i};{M})\) is the conditional probability distribution predicted by model \({M}\).
Thus, the average negative log-likelihood estimates the residual coding cost after model prediction.

Let \(B_{{M}}\) denote the average UTF-8 storage cost of the original text per token under the tokenizer of model \({M}\), and let \(N_{{M}}\) denote the total inference FLOPs required to process the sequence. The  information capacity for text compression is defined as
\begin{equation}
\mathrm{IC}_{\mathrm{text}}({M})
=
\frac{
B_{{M}}
-
\frac{1}{L-1}
\sum_{i=2}^{L}
-\log_2 p(x_i\mid x_{<i};{M})
+
b
}
{
\log_2
\left(
N_{{M}}/(L-1)
\right)
},
\label{eq:text_ic}
\end{equation}
Here \(\mathrm{IC}_{\mathrm{text}}\) is the empirical text-compression information capacity, \(B_{{M}}\) is measured in bits per token, \(N_{{M}}\) is the numerical FLOP count, and \(b\) is a dataset-dependent offset in bits per token, fixed across models on the same dataset. The numerator is the per-token compression gain after model-assisted prediction, and the denominator is the logarithmic inference cost per predicted token. This metric jointly reflects tokenizer efficiency, probabilistic prediction quality and inference complexity. Thus, the information capacity quantifies the efficiency with which inference computation is traded for reduced communication bandwidth requirements. Specifically, a higher information capacity indicates a greater reduction in the number of bits to be transmitted per token for each unit of logarithmic computational cost, reflecting a more efficient use of model prediction to compress text while preserving lossless reconstruction.

To connect the empirical metric in Eq.~\eqref{eq:text_ic} to the graph-entropy formulation of information capacity, we examine the residual coding cost in its numerator. We first express this cost in terms of the model's next-token probabilities and then relate its expectation to the conditional graph entropy required for lossless reconstruction. We use a decoder-only LLM, together with a reversible tokenizer, as an autoregressive probability model for text compression. Its causal attention mechanism restricts each prediction to the preceding tokens, allowing the conditional probabilities used for entropy coding to be reproduced from previously decoded tokens during decompression. Conditioning on the initial token \(x_1\), the ideal description length of the remaining sequence is
\begin{equation}
\begin{aligned}
\ell_M(x_{2:L}\mid x_1)
&= -\log_2 p(x_{2:L}\mid x_1;M) \\
&= \sum_{i=2}^{L} -\log_2 p(x_i\mid x_{<i};M).
\end{aligned}
\label{eq:predictive_description_length}
\end{equation}
Here \(\ell_M\) is measured in bits and represents the coding length before termination and finite-precision overhead. Arithmetic coding approaches this length while permitting exact reconstruction. The contribution \(-\log_2 p(x_i\mid x_{<i};M)\) therefore measures the additional description required for token \(x_i\) given its decoded context. The initial token must be supplied or encoded separately and is excluded from the conditional rate reported here.

The connection to graph entropy follows from the distinguishability requirement of lossless reconstruction. Model prediction enables the communication system to exploit contextual information and learned statistical dependencies, thereby reducing the amount of information that must be explicitly transmitted for lossless reconstruction. For a given decoded prefix \(x_{<i}\), any two distinct possible next tokens must remain distinguishable, yielding a complete task distinguishability graph \(G_{\mathrm{text}}\) on the conditional support. Let \(\rho\) denote the true source distribution and \(X_i\) the random token whose realization is \(x_i\). By the cross-entropy decomposition, the expected predictive coding cost can be expressed as
\begin{equation}
\begin{aligned}
&\mathbb{E}_{\rho}
\left[-\log_2 p(X_i\mid X_{<i};M)\right] \\
&\quad = H_{G_{\mathrm{text}}}(X_i\mid X_{<i}) \\
&\qquad + \mathbb{E}_{\rho}
\left[
D_{\mathrm{KL}}
\left(
\rho(\cdot\mid X_{<i})
\,\Vert\,
p(\cdot\mid X_{<i};M)
\right)
\right].
\end{aligned}
\label{eq:coding_graph_entropy_connection}
\end{equation}
Here, the graph entropy is evaluated under \(\rho\), and \(D_{\mathrm{KL}}\) denotes the Kullback--Leibler divergence with base-two logarithms. The divergence quantifies the additional information required for transmission due to prediction mismatch. A model with stronger predictive capability can more accurately capture the conditional source distribution, reducing this mismatch and consequently shortening the expected description length. Thus, improved model prediction translates into a reduction in the amount of information that must be explicitly transmitted while preserving exact reconstruction. Accordingly, the sample-average negative log-likelihood provides an operational estimate of the residual communication cost after model prediction.

In Eq.~\eqref{eq:text_ic}, the average \(\ell_M/(L-1)\) supplies an operational estimate of the residual communication cost. Subtracting it from the UTF-8 reference cost \(B_M\) measures the compression saving per predicted token, with \(b\) providing the stated dataset-specific calibration. Normalization by \(\log_2[N_M/(L-1)]\) measures this saving relative to logarithmic inference cost, where \(N_M\) is the numerical total FLOP count and \(N_M/(L-1)>1\). The resulting metric preserves the communication-saving-to-computation structure of information capacity. Its UTF-8 baseline and calibration offset are empirical choices, so it is interpreted as an operational counterpart of the graph entropy formulation rather than an exact evaluation of its entropy difference.

\subsection*{Law of Familial Model}

The Law of Familial Model establishes a theoretical relationship between the degree of homology within a model family and the computation efficiency advantage of relay inference over non-relay inference. Compatible intermediate representations allow the larger model to reuse computation already performed by the smaller model. Stronger degree of homology enables such reuse for a greater proportion of inputs, reducing redundant processing and lowering the mean computational cost. For a specific model family  achieving the same positive entropy gain under both inference schemes, this cost reduction translates into a greater inference efficiency gain as measured by the information capacity. The law therefore provides guidance for selecting and optimizing familial models by emphasizing computational compatibility alongside individual model performance~\cite{song2025theoretical}. Model selection should consider how effectively smaller and larger models can reuse intermediate computation, while optimization can focus on aligning their representations and improving the interfaces through which computation is transferred and continued. These considerations support the development of model families whose members collaborate efficiently across scales while preserving task effectiveness.

\subsubsection*{Derivation of the familial inference efficiency gain}

Consider a smaller and a larger model from the same model family, with each evaluated input processed first by the smaller model and subsequently by the larger model. Let \(N_{\mathrm{small}}\) denote the smaller model’s standalone inference cost per input and \(N_{\mathrm{large}}\) the larger model’s cost of performing inference from scratch on the raw input, with both costs measured as numerical FLOP counts in a fixed reference unit. We assume \(0<N_{\mathrm{small}}\leq N_{\mathrm{large}}\) and \(N_{\mathrm{large}}>1\). For the same task \(q\) and input distribution, both inference schemes are assumed to achieve the same positive mean entropy gain \(\Delta H_q\), defined as the reduction from source entropy to residual graph entropy.

In non-relay inference, both models process the input independently, giving a total cost of \(N_{\mathrm{small}}+N_{\mathrm{large}}\). In relay inference, the degree of homology \(\alpha\in[0,1]\) specifies the proportion of inputs for which the larger model can reuse the smaller model's intermediate computation. Under the ideal reuse assumption, this computation replaces an equivalent amount of work in the larger model, leaving an additional cost of \(N_{\mathrm{large}}-N_{\mathrm{small}}\). The total cost for a successfully relayed input is therefore \(N_{\mathrm{large}}\). For the remaining proportion \(1-\alpha\), the larger model restarts from the raw input. Neglecting transfer and adaptation overhead, the mean computational costs are
\begin{equation}
\begin{alignedat}{2}
&\overline{N}_{\text{non-relay}}
&&= N_{\mathrm{small}}+N_{\mathrm{large}},\\
&\overline{N}_{\mathrm{relay}}
&&= \alpha\left[N_{\mathrm{small}}
+(N_{\mathrm{large}}-N_{\mathrm{small}})\right]\\
&&&\quad {}+(1-\alpha)
\left(N_{\mathrm{small}}+N_{\mathrm{large}}\right)\\
&&&= N_{\mathrm{large}}+(1-\alpha)N_{\mathrm{small}}.
\end{alignedat}
\label{eq:familial_mean_costs_methods}
\end{equation}
Here \(\overline{N}_{\mathrm{relay}}\) and
\(\overline{N}_{\text{non-relay}}\) are the mean costs per input under the two schemes.

We compute system-level information capacity by dividing the mean entropy gain by the logarithm of the mean computational cost. Because the entropy gain is identical and positive under both schemes, it cancels in their capacity ratio, yielding
\begin{equation}
\begin{aligned}
\Gamma_{\mathrm{Fam}}
&=
\frac{\mathrm{IC}_{q}^{\mathrm{relay}}}
{\mathrm{IC}_{q}^{\text{non-relay}}}
=
\frac{
\Delta H_q/\log_2\overline{N}_{\mathrm{relay}}
}{
\Delta H_q/\log_2\overline{N}_{\text{non-relay}}
}\\[4pt]
&=
\frac{
\log_2\!\left(N_{\mathrm{small}}+N_{\mathrm{large}}\right)
}{
\log_2\!\left[N_{\mathrm{large}}
+(1-\alpha)N_{\mathrm{small}}\right]
}.
\end{aligned}
\label{eq:familial_gain_derivation_methods}
\end{equation}
This recovers Eq.~\eqref{eq:fam_gain_layer_results}. For fixed model costs, increasing \(\alpha\) reduces the mean relay cost while preserving the entropy gain. 

\subsection*{Law of Multi-model Collaboration}
The Law of Multi-model Collaboration extends the graph entropy formulation from  model families to multi-model systems. A non-ensemble system invokes multiple models separately and then selects or post-processes their outputs using an external rule. In contrast, an ensemble system permits interaction among models through intermediate representations, confidence estimates, task states or semantic contexts~\cite{du2023improving,xiong2023examining,zhang2025enhanced}. The ensemble can therefore adaptively select the most useful model or model combination for each input. By characterizing the performance scaling of ensemble and non-ensemble systems, the law provides a theoretical basis for distributed collective intelligence in which model integration, coordinated interaction and knowledge sharing can enable collective capabilities beyond those of individual models.

To characterize how entropy gain varies with the parameter budget, we draw on empirical scaling laws for language models and their extension to multi-model collaboration~\cite{kaplan2020scaling,hoffmann2022training,lu2025law}. Within our graph entropy framework, entropy gain measures the reduction from source entropy to the residual graph entropy enabled by the model system's inference capabilities. For a fixed source distribution, greater entropy gain corresponds to less information requiring explicit transmission and is bounded by the source entropy. We describe this relationship using the saturating power law \(\Delta H(P)=\Delta H_{\infty}-AP^{-\beta}\), where \(\Delta H_{\infty}\) denotes the fitted asymptotic gain and \(AP^{-\beta}\) represents the remaining gap at parameter budget \(P\). This relation captures increasing entropy reduction with diminishing marginal returns as the parameter budget grows.

\subsubsection*{Scaling analysis of the Law of Multi-model Collaboration}

We evaluate candidate ensemble and non-ensemble configurations and record their parameter budgets and entropy gains. Parameter budgets count the parameters of the models involved in executing the task, expressed in billions. Entropy gains are evaluated using a common source reference and consistent information units. Following the frontier-based methodology of multi-model scaling analysis~\cite{lu2025law}, we construct the Pareto upper envelope separately for the two system types~\cite{donoway2026quantifying}. A configuration is retained if no other evaluated configuration achieves an equal or higher entropy gain with an equal or smaller parameter budget, with at least one strict improvement. The corresponding budget-constrained frontier is
\begin{equation}
\widehat{\Delta H}_{t}^{\mathrm{front}}(P)
=
\max_{\substack{c\in\mathcal{C}_{t}\\P_c\leq P}}
\widehat{\Delta H}_c,
\label{eq:entropy_gain_frontier_methods}
\end{equation}
where \(t\in\{\mathrm{ens},\text{non-ens}\}\) identifies the system type, \(\mathcal{C}_{t}\) is its set of evaluated configurations, and \(P_c\) and \(\widehat{\Delta H}_c\) are the parameter budget and measured mean entropy gain of configuration \(c\), respectively. This frontier gives the largest observed entropy gain achievable within budget \(P\).

We sample the retained frontier points and fit the saturating power-law relation in Eq.~\eqref{eq:entropy_gain_scaling}. For each dataset and system type, the coefficients are estimated independently by nonlinear least squares,
\begin{equation}
\left(
\widehat{\Delta H}_{\infty},
\widehat{A},
\widehat{\beta}
\right)
=
\underset{\Delta H_{\infty},\,A>0,\,\beta>0}{\arg\min}
\sum_{j=1}^{n}
\left[
\Delta H_j
-
\left(
\Delta H_{\infty}-A P_j^{-\beta}
\right)
\right]^2.
\label{eq:entropy_gain_fitting_methods}
\end{equation}
Here \(n\) is the number of sampled frontier points, and \(P_j\) and \(\Delta H_j\) denote the parameter budget and entropy gain of the \(j\)-th point, respectively. The fitted coefficients \(\widehat{\Delta H}_{\infty}\), \(\widehat{A}\) and \(\widehat{\beta}\) describe the asymptotic gain, the magnitude of the finite-budget shortfall and the rate at which this shortfall decreases, respectively.

Fitting is performed directly in the entropy gain domain, with each sampled frontier point contributing equally to the objective. The positivity constraints on \(A\) and \(\beta\) ensure that the fitted gain increases with parameter budget while exhibiting diminishing marginal improvements. Applying the same procedure to both system types enables comparison of their attainable entropy gains, scaling exponents and fitted asymptotes. These curves characterize the empirical frontier of the evaluated configurations, and the asymptotic gains represent model-based extrapolations beyond the observed parameter range.

\subsection*{Evaluation datasets}

The evaluation uses four text datasets.

\textbf{Mixed text} is a multilingual corpus compiled from diverse sources, including books, webpages, code and published papers. It is used to provide a broad evaluation of compression behavior across heterogeneous text types.

\textbf{FinePDFs-en} is the English subset of FinePDFs~\cite{kydlicek2025finepdfs}. It consists of text extracted from publicly available PDF files and is used to evaluate compression on PDF-derived English text.

\textbf{Ch-FineWeb-Edu} is a Chinese educational corpus from the OpenCSG Chinese corpus~\cite{yu2025opencsg}. It is used to evaluate Chinese text modeling and compression efficiency.

\textbf{FineWeb-Edu} is an English educational web corpus filtered from FineWeb~\cite{penedo2024fineweb}. It is used to evaluate compression on high-quality English webpages.

The datasets differ in language, source format and domain. This heterogeneity is used to test whether the proposed laws hold across substantially different text distributions rather than only on a single benchmark.

\subsection*{Evaluated model families}

The evaluation includes 39 open-source language models from 13 model series. The model collection covers both dense and mixture-of-experts architectures, including Qwen3-Base~\cite{qwen2025qwen3}, Qwen1.5~\cite{qwen2023technical}, Llama-3~\cite{dubey2024llama3}, InternLM2.5~\cite{cai2024internlm2}, GLM-4-Base~\cite{zeng2024chatglm}, Seed-OSS-Base, Gemma-3-Base~\cite{gemmateam2025gemma3}, Hunyuan-Pretrain~\cite{hunyuan2024large}, Ministral-3-Base~\cite{liu2026ministral3}, DeepSeek-V3.1-Base~\cite{deepseekai2024deepseekv3}, DeepSeek-V2~\cite{deepseekai2024deepseekv2}, GLM-4.5-Base~\cite{glmteam2025glm45} and MoE variants of Qwen1.5. Multiple model scales are included within several families to examine intra-family invariance of information capacity.

\bibliography{paper}

\section*{Data availability}

The paper uses four public text datasets, which are Mixed text, FinePDFs-en, Ch-FineWeb-Edu and FineWeb-Edu. Mixed text is a multilingual corpus compiled from public sources including books, webpages, code and published papers. The other three datasets are derived from the public FinePDFs, OpenCSG Chinese corpus and FineWeb, respectively. The evaluation uses publicly available checkpoints of open-source language models.


\section*{Author contributions}


X.L. initiated and supervised the research. J.H. developed the overall theoretical derivation and experimental evaluation of the three laws and was responsible for writing the manuscript. C.Y. conducted the experimental validation of the Law of Information Capacity.  J.S. contributed to the refinement of the mathematical formulation and experimental methodology. All authors discussed the results, contributed to the manuscript and approved the final version.

\section*{Competing interests}

The authors declare no competing interests.

\section*{Acknowledgements}

We thank H. Hu for his valuable assistance with the theoretical derivations based on graph entropy.

\section*{Funding}

This study received no funding.

\end{document}